\documentclass[11pt]{article}

\usepackage{multirow}
\usepackage{tgpagella}
\usepackage{mathpazo}
\usepackage{dsfont}
\usepackage[dvipsnames,table]{xcolor}
\definecolor{lo}{RGB}{255,249,232}  %
\definecolor{hi}{HTML}{F25022}    %
\definecolor{gain}{HTML}{00A4EF}  %
\usepackage{inconsolata}
\usepackage{xspace}

\newcommand{\method}{\textsc{Solo}\xspace}
\usepackage{tikz}
\usetikzlibrary{arrows.meta}
\makeatletter
\newcommand{\ruleArrowHead}{\smash{\raisebox{\dimexpr\ht\@arstrutbox+\belowrulesep+0.5\cmidrulewidth\relax}{\llap{\tikz[baseline=0pt]\draw[line width=\cmidrulewidth,-{Straight Barb[length=3pt,width=6pt]}] (-6pt,0)--(0,0);}}}}
\makeatother
\newcommand{\graymidrule}{%
    \arrayrulecolor{black!35}\midrule\arrayrulecolor{black}
    }

\usepackage[textsize=tiny]{todonotes}

\usepackage[letterpaper, margin=0.75in, top=0.6in, bottom=0.7in]{geometry}

\usepackage[T1]{fontenc}
\usepackage[utf8]{inputenc}
\usepackage{microtype}
\usepackage{parskip}        %
\usepackage{graphicx}
\usepackage{subcaption}
\usepackage{array}
\usepackage{booktabs}
\usepackage{amsmath}
\usepackage{amssymb}
\usepackage{amsthm}
\usepackage{amsfonts}
\usepackage{nicefrac}
\usepackage{algorithm}
\usepackage{algpseudocode}
\usepackage{wrapfig}
\definecolor{linkblue}{HTML}{000080}
\usepackage[
    colorlinks=true,
    linkcolor=linkblue,
    citecolor=linkblue,
    urlcolor=linkblue
  ]{hyperref}
\usepackage{url}
\usepackage{natbib}
\setcitestyle{authoryear,round,citesep={;},aysep={,},yysep={;}}
\usepackage{caption}
\usepackage{enumitem}
\setlist{leftmargin=*}
\usepackage{fontawesome5}
\usepackage{duckuments}

\definecolor{darkred}{rgb}{0.6, 0, 0}
\definecolor{accentline}{HTML}{DB2777}   %
\definecolor{accentbg}{HTML}{FCE7F3}     %
\definecolor{rowbase}{HTML}{F4F4F5}      %
\definecolor{rowalt}{HTML}{E6F4F2}       %
\definecolor{rowours}{HTML}{FCE7F3}      %

\newcommand{\dashedmidrule}{%
  \noalign{\vskip -7pt}%
  \multicolumn{10}{@{}c}{\cleaders\hbox to 4pt{\hss\rule{2pt}{0.4pt}\hss}\hfill}\\[-1.5pt]%
}

\graphicspath{{figures/}}

\newif\ifshowrev
\showrevtrue
\ifshowrev
  \colorlet{rev}{red}\colorlet{revlink}{red}
\else
  \colorlet{rev}{black}\colorlet{revlink}{linkblue}
\fi

\newcommand{\papertitle}{SOLO: Self-Supervised On-Policy RL from\\Offline Agent Interactions}

\newcommand{\paperauthors}{Ethan Mendes$^{*\mkern2mu\spadesuit\mkern2mu\diamondsuit}$, Syrine Belakaria$^{\spadesuit}$, Alan Ritter$^{\diamondsuit}$, Jennifer Neville$^{\spadesuit}$, Jihoon Tack$^{\spadesuit}$}
\newcommand{\paperaffil}{$^{\spadesuit}$\,Microsoft Research, $^{\diamondsuit}$\,Georgia Institute of Technology}
\newcommand{\corremail}{emendes3@gatech.edu, jihoontack@microsoft.com}

\begin{document}

\begin{center}
{\LARGE\bf \papertitle}\\[8pt]
{\normalsize \paperauthors}\\[2pt]
{\normalsize\bf \paperaffil}\\[6pt]
\end{center}
\begingroup
\renewcommand{\thefootnote}{}
\footnotetext{$^*$Work done during an internship at Microsoft Research.}
\footnotetext{Correspondence to: \texttt{\corremail}}
\endgroup
\noindent\rule{\textwidth}{0.4pt}

\begin{abstract}
Online reinforcement learning (RL) has driven progress in large language model (LLM) agents, but building and running RL environments that faithfully simulate real-world workflows has become a bottleneck. We propose \method, a framework for on-policy RL from recorded interactions (i.e., offline trajectories) without building or simulating such environments. Our key idea is to turn offline trajectories into self-supervised tasks that train agents to reason about how actions play out in the environment. Specifically, we replace random actions or observations with plausible alternatives and reward the policy for identifying them in a single response. Across agent benchmarks, \method outperforms behavior cloning and world modeling baselines and provides an effective initialization for online RL. More importantly, \method achieves large gains on tasks harder than those seen in training and transfers to a new task in the same environment, where behavior cloning collapses, suggesting that learning to reason about environment dynamics helps agents generalize beyond their training data. Finally, being on-policy, \method avoids the forgetting of behavior cloning when learning new domains sequentially.
\end{abstract}

\bigskip
\begin{figure}[h]
    \vspace{-24pt}
    \centering
    \includegraphics[width=\linewidth]{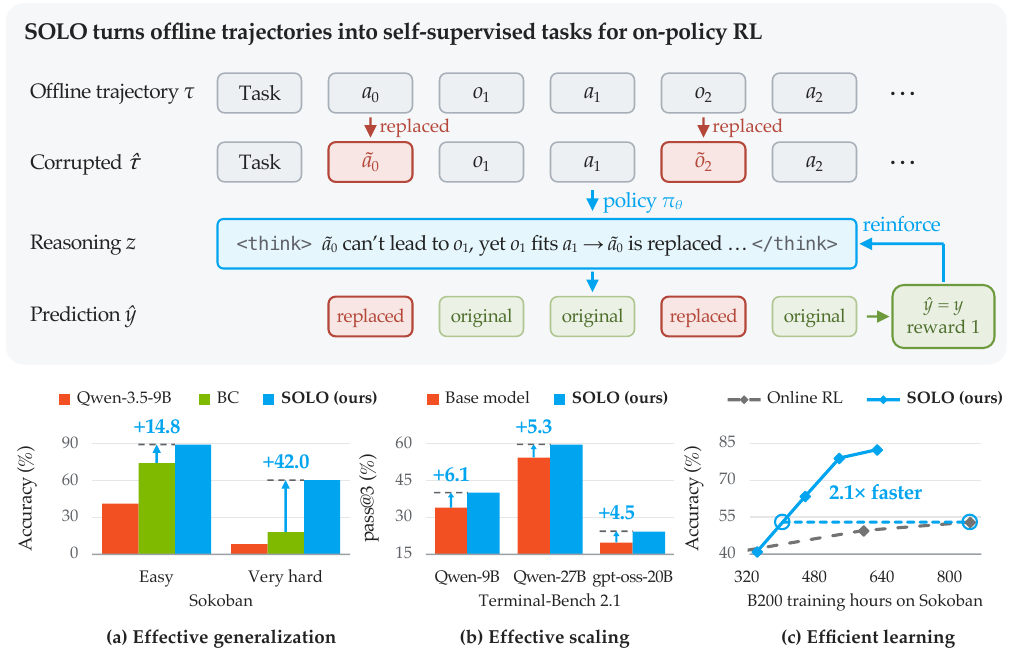}
    \par\vspace{2pt}
    \captionsetup{skip=3pt}
    \caption{\textbf{Overview of \method.} (Top) \method replaces selected actions and observations of an offline trajectory with plausible alternatives, and trains the policy with on-policy RL to reason about the corrupted trajectory and identify the replacements in a single rollout. (Bottom) \method (a) generalizes to harder Sokoban puzzles than behavior cloning (BC), both trained from Qwen-3.5-9B; (b) improves Terminal-Bench 2.1 pass@3 of larger models and models from a different family; and (c) learns more efficiently than online RL on Sokoban, using only offline trajectories. Arrows show the gain in accuracy points.}
    \label{fig:overview}
\end{figure}

\section{Introduction}
\label{sec:intro}

Large language model (LLM) agents have recently made remarkable progress on agentic tasks including software engineering~\citep{jimenez2024swebench,yang2024swe}, terminal use~\citep{merrill2026terminal}, and computer use~\citep{xie2024osworld}. Much of this progress follows a common recipe for hill climbing with reinforcement learning (RL)~\citep{guo2025deepseek,team2025kimik2,liu2025deepseek}: first, build RL environments that reflect the target task~\citep{pan2025training,yang2026swe,wang2026cua}, then train the agent with online RL algorithms such as PPO~\citep{schulman2017proximal} and GRPO~\citep{shao2024deepseekmath}. Realistic environments that support long-horizon interactions are particularly important because they allow agents to learn from diverse experiences collected through their own rollouts.

However, building such environments has become the main bottleneck of this recipe, as several challenges exist. (i) Environment construction is labor-intensive and costly: a single high-fidelity environment can cost hundreds of thousands of dollars~\citep{denain2026faq}. Much of this cost comes from making tasks verifiable, free of bugs, and robust to reward hacking~\citep{chowdhury2024swebenchverified,zhu2026establishing,macdiarmid2025natural}, which becomes increasingly difficult as target workflows grow more realistic and long-horizon (e.g., simulating an entire organization). (ii) Even carefully built environments suffer from a sim-to-real gap, as benchmark tasks often differ from how agents are used in practice~\citep{tack2026llms,zhou2026mind}. (iii) Rewards are often sparse, provided only at the end of long multi-step rollouts~\citep{zhou2024archer}. Moreover, running these environments is itself expensive, as online RL can require maintaining thousands of hosted sandboxes throughout training~\citep{team2025kimik2}.

In this paper, we ask whether agents can learn from recorded experience, i.e., offline agent interaction trajectories~\citep{raoof2026openthoughts,song2026agent}, without having to build or run environments specifically for online training. Such trajectories are a by-product of deployment (e.g., logs of coding agents' commands in users' terminals) and need no reward function, verifier, or sandbox to collect. Learning from them thus avoids the cost of constructing and maintaining environments, while capturing real-world workflows that are difficult to simulate. However, the behavior policy that generated these trajectories may be unknown, and even when it is known, it may differ substantially from the current policy, making the recorded actions difficult to use directly for RL~\citep{levine2020offline}.

To this end, we present \method, a framework for on-policy RL from offline agent trajectories. Our key idea is to turn recorded trajectories into verifiable, self-supervised tasks
that train agents to reason about environment dynamics and improve cross-task generalization. Specifically, inspired by ELECTRA's~\citep{clark2020electra} discriminative pretraining objective, we replace selected actions or observations in a recorded trajectory with plausible alternatives and ask the agent to identify the replacements by inferring whether actions and observations are consistent with each other. The policy is then rewarded for correctly identifying the replacements, allowing it to improve through standard on-policy RL updates.
As this reward is derived automatically from the task construction rather than from task success, \method can learn from both successful and failed trajectories. Furthermore, the resulting tasks require only a single step of reasoning, reducing the cost of on-policy RL by avoiding multi-step rollouts in the original environment.

We demonstrate the efficacy of \method across multiple agent benchmarks, where it outperforms offline training baselines based on behavior cloning~\citep{pomerleau1991efficient} and world modeling~\citep{ha2018world,zhang2025agent}.
More importantly, \method achieves substantial gains on harder tasks and under task distribution shift, suggesting that learning to reason about environment dynamics helps generalization.
Additionally, since \method only performs on-policy RL updates, we can perform effective continual learning on multiple domains without forgetting~\citep{shenfeld2026rl,chen2026onpolicyrlforgetting,yang2026nemotron}, unlike behavior cloning, which uses negative log-likelihood loss. 
Finally, when a verifiable environment is available, initializing online RL from a \method checkpoint leads to faster learning and can reach higher final performance than initializing from the base model.

In summary, our contributions are as follows:
\begin{itemize}[topsep=0.0pt,itemsep=0.2pt,leftmargin=5.5mm]
    \item We show that agents can learn to reason about environment dynamics from offline interaction trajectories without building or running environments.
    \item We propose \method, a framework that enables on-policy RL by turning offline trajectories into self-supervised tasks that require only single-step reasoning over text.
    \item Across multiple agent benchmarks and model sizes and architectures, \method outperforms offline learning baselines, with substantial gains on harder tasks and under distribution shifts.
    \item We show that \method provides an effective initialization for subsequent online RL and that, in some settings where online RL struggles, \method alone learns faster and performs better than online RL.
\end{itemize}

\section{\method: Self-Supervised On-Policy RL from Offline Trajectories}
\label{sec:method}

In this section, we present \method, a framework for self-supervised on-policy RL from offline agent trajectories. We first introduce our problem setup in \S\ref{subsec:problem_setup}. We then outline our framework for synthesizing self-supervised RL tasks from offline trajectories in \S\ref{subsec:ssl-task}. Finally, we describe how we train the policy on these self-supervised tasks with on-policy RL in \S\ref{subsec:rl}.

\subsection{Problem Setup}
\label{subsec:problem_setup}

We aim to train an LLM agent to reason and act in an environment using only offline trajectories. Formally, we are given a dataset $\mathcal{D}_{\mathtt{off}}=\{\tau_i\}_{i=1}^{N}$, where each trajectory $\tau=(p,a_0,\cdots,a_{T-1},o_T,r)$ records the interaction of an unknown behavior policy $\pi_b$ (e.g., a human or another agent) with an environment $\mathcal{E}$. We model this interaction as a finite-horizon process, with the task specified in the prompt $p$. At each step $t$, the behavior policy selects an action $a_t \sim \pi_{\mathtt{b}}(\cdot \mid h_t)$ given the interaction history $h_t=(p,a_0,\cdots,o_t)$, and the environment returns the next observation $o_{t+1} \sim P_{\mathcal{E}}(\cdot \mid h_t,a_t)$. The terminal reward $r=\mathtt{Reward}(o_T)$ measures task performance from the final observation.

We train an LLM policy $\pi_\theta$ on $\mathcal{D}_{\mathtt{off}}$ without further interaction with the environment. At evaluation time, the agent receives a prompt $p^{\mathrm{eval}}$ specifying the task and interacts with $\mathcal{E}$ by selecting actions based on its own interaction history. We evaluate $\pi_\theta$ with the conventional expected terminal reward $\mathbb{E}[\mathtt{Reward}(o_T^{\mathrm{eval}})]$, where $o_T^{\mathrm{eval}}$ is the final observation of this interaction.

\subsection{Synthesizing Self-Supervised Tasks from Offline Trajectories}
\label{subsec:ssl-task}

We first describe how \method synthesizes self-supervised RL tasks from offline trajectories. While offline trajectories are relatively easy to collect, the behavior policy that generated them is often unknown (e.g., a human demonstrator or a proprietary model), and its reasoning traces may be unavailable. Even when such traces are available, learning directly from offline trajectories can still be challenging; e.g., behavior cloning requires the agent to imitate reasoning and actions generated by a behavior policy that may differ substantially from the current policy, making learning difficult~\citep{mirzadeh2020improved,li2025small}.

In this paper, we use offline trajectories for self-supervised learning (SSL)~\citep{devlin2019bert,chen2020simple,he2022masked}
by turning them into self-supervised reasoning tasks that train the agent to reason about environment dynamics. Intuitively, learning to reason about how an environment responds to actions can help an agent anticipate the consequences of its own actions, even when pursuing a different goal. We formulate each task as a single-step reasoning problem that the policy can solve entirely in text, avoiding the cost of running the environment at each step of a multi-step rollout.

\textbf{SSL task design.}
We draw inspiration from ELECTRA \citep{clark2020electra}, which proposes a language model pretraining method that replaces randomly selected tokens in a sequence with plausible alternatives and trains a model to predict whether each token is original or replaced. We adapt this task to offline trajectories by replacing randomly selected actions or observations and asking the policy to identify the replacements. This design has several advantages: (i) replacement detection encourages \emph{bidirectional reasoning}, as the policy uses both earlier and later steps to judge whether an action or observation fits its context, and (ii) each position has a simple verifiable binary label corresponding to its origin.

Formally, given an offline trajectory $\tau=(p,a_0,\ldots,a_{T-1},o_T,r)\in\mathcal{D}_{\mathtt{off}}$, we construct a corrupted sequence $\hat{\tau}$ while keeping the task prompt $p$ and the terminal observation $o_T$ fixed. For each action position $t=0,\ldots,T-1$ and each intermediate observation position $t=1,\ldots,T-1$, we independently draw $m_t^a\sim\mathrm{Bernoulli}(\alpha)$ and $m_t^o\sim\mathrm{Bernoulli}(\alpha)$, respectively, where $\alpha$ is a hyperparameter. A draw of $1$ selects the corresponding position for replacement. Let $\mathcal{A}=\{a_0,\ldots,a_{T-1}\}$ and $\mathcal{O}=\{o_1,\ldots,o_{T-1}\}$ be the actions and intermediate observations of the trajectory. If $m_t^a=1$, we sample a replacement action $\tilde{a}_t$ from $\mathcal{A}\setminus\{a_t\}$, and if $m_t^o=1$, we sample a replacement observation $\tilde{o}_t$ from $\mathcal{O}\setminus\{o_t\}$. We sample without replacement, so each action or observation of the trajectory is used at most once. We only draw replacements whose content differs from the original, resampling otherwise, so every selected position is labeled as replaced. Replacements thus come from the trajectory itself and, therefore, match its format and style. Appendix~\ref{app:env_settings} describes additional domain-specific selection variants that help account for task difficulty and structure. Unselected positions keep their original values, i.e., $\hat{a}_t=\tilde{a}_t$ if $m_t^a=1$ and $\hat{a}_t=a_t$ otherwise (likewise for $\hat{o}_t$), giving $\hat{\tau}=(p,\hat{a}_0,\hat{o}_1,\ldots,\hat{a}_{T-1},o_T)$.

We then record whether each action and intermediate observation matches the original:
\begin{equation}
y_t^a=\mathbb{1}[\hat{a}_t=a_t], \quad t=0,\ldots,T-1,
\qquad
y_t^o=\mathbb{1}[\hat{o}_t=o_t], \quad t=1,\ldots,T-1.
\end{equation}
The ground truth $\mathbf{y}=(y_0^a,y_1^o,y_1^a,\ldots,y_{T-1}^o,y_{T-1}^a)$ lists these values in trajectory order. 
Notably, \method{} \textit{does not} require any additional synthetic data generation, which not only reduces overhead, but also avoids the need to carefully curate prompts and filtering pipelines as in prior work~\citep{lu2026golden}.

\subsection{Learning to Reason about Environment Dynamics from Self-Supervised Tasks}
\label{subsec:rl}

We now describe how we train the policy on the synthesized self-supervised tasks using on-policy RL. Since the ground truth $\mathbf{y}$ is known by construction, the policy can be trained on its own responses without interacting with the environment. Inspired by advantage conditioning~\citep{kumar2019reward,schmidhuber2019reinforcement,chen2021decision}, we give the policy a prompt $q$ containing the corrupted trajectory $\hat{\tau}$ and condition it on the original trajectory's terminal reward $r$, so that the policy can also learn from failed trajectories by reasoning about why the task failed. Given $q$ and $r$, the policy reasons about the corrupted trajectory and predicts $\hat{\mathbf{y}}$, its estimate of the ground truth $\mathbf{y}$, in a single response. We assign a reward of $1$ if $\hat{\mathbf{y}}$ exactly matches the ground truth $\mathbf{y}$ and $0$ otherwise, i.e., $r_{\mathtt{SSL}}(\hat{\mathbf{y}},\mathbf{y}) = \mathbb{1}[\hat{\mathbf{y}}=\mathbf{y}]$. In practice, we also use a small format reward (see Appendix~\ref{app:training}).

\textbf{RL objective.}
Formally, for each synthesized task $(q,r,\mathbf{y})$, we sample a single-step rollout $(z,\hat{\mathbf{y}}) \sim \pi_\theta(\cdot\mid q,r)$ from the current policy, where $z$ is its reasoning and $\hat{\mathbf{y}}$ is its final prediction. We maximize the expected reward over synthesized tasks using on-policy rollouts as follows:
\begin{equation}
\max_{\theta}\;
\mathbb{E}_{(q,r,\mathbf{y})\sim\mathcal{D}_{\mathtt{SSL}},\;(z,\hat{\mathbf{y}})\sim\pi_\theta(\cdot\mid q,r)}
\left[r_{\mathtt{SSL}}(\hat{\mathbf{y}},\mathbf{y})\right],
\end{equation}
where $\mathcal{D}_{\mathtt{SSL}}$ is the distribution of tasks synthesized from $\mathcal{D}_{\mathtt{off}}$. We can optimize $\theta$ using any on-policy RL algorithm, such as GRPO~\citep{shao2024deepseekmath}. At evaluation time, we condition the policy on the desired outcome by prompting it to generate actions that lead to a successful trajectory, i.e., $\pi_\theta(\cdot|p,r=1)$.

\textbf{Curriculum.} We use exact match rather than per-position accuracy as the reward to avoid potentially reinforcing faulty reasoning for a partially correct $\hat{\mathbf{y}}$.
However, in domains with long trajectories, exact matches are rare early in training, which makes it harder to collect rollouts that provide a learning signal. In these domains, we first train on tasks with shorter trajectory length and gradually introduce tasks with longer ones~\citep{bengio2009curriculum}. Specifically, we sort the dataset by increasing trajectory length and move a task to the back of the queue for later resampling if its rollout rewards are all 0 or all 1 (i.e., the within-group standard deviation of the rewards is zero).

\section{Experiments}
\label{sec:experiments}
\label{sec:experimental_setup}

\begin{figure*}[t]
\centering
\includegraphics[width=\textwidth]{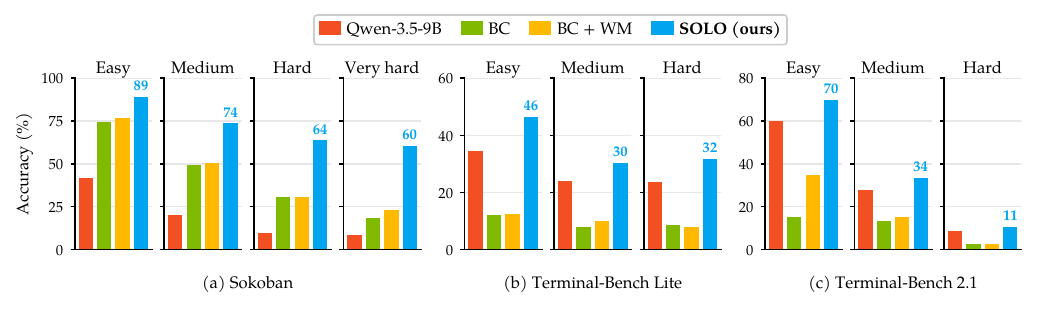}
\par\vspace{-3pt}
\captionsetup{skip=0pt}
\caption{\textbf{\method outperforms the baselines at every difficulty level.} Accuracy (\%, pass@1) of Qwen-3.5-9B trained with each method on in-distribution tasks and on held-out tasks of increasing difficulty. (a) Sokoban difficulty is set by the number of boxes: easy (one or two boxes, as in training), medium (three), hard (four), and very hard (five). (b, c) Terminal-Bench Lite and Terminal-Bench 2.1 tasks are grouped by their difficulty annotations.}
\label{fig:ood_difficulty}
\vspace{-6pt}
\end{figure*}

\begin{figure*}[t]
\centering
\includegraphics[width=\textwidth]{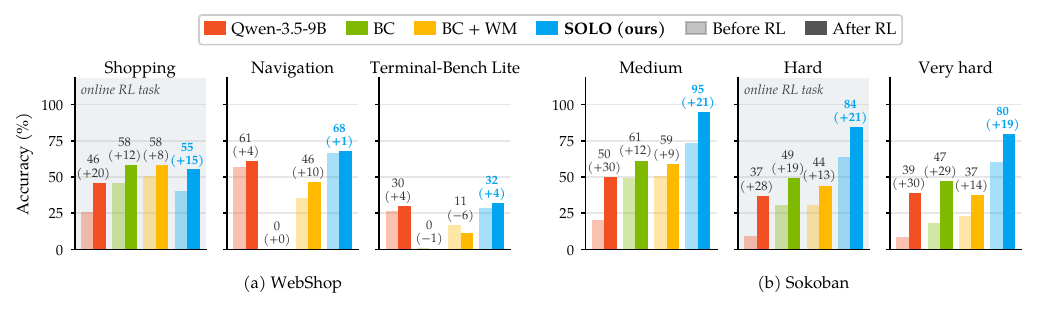}
\par\vspace{-3pt}
\captionsetup{skip=0pt}
\caption{\textbf{\method provides an effective initialization for online RL.} Accuracy (\%, pass@1) of each starting model before (light) and after (dark) online RL; numbers give the accuracy after online RL and, in parentheses, its change from before online RL. (a) Online RL on WebShop shopping tasks, evaluated on shopping, navigation (new task), and Terminal-Bench Lite (new environment). (b) Online RL on hard Sokoban puzzles, evaluated on medium, hard, and very hard puzzles. Shaded panels indicate the online RL task.}
\label{fig:rl_dumbbell}
\vspace{-6pt}
\end{figure*}

We provide an empirical evaluation of \method by investigating the following research questions (RQs):
\begin{itemize}[topsep=0.0pt,itemsep=0.2pt,leftmargin=10mm]
    \item[\textbf{RQ1.}] Does \method generalize beyond its training tasks, i.e., to harder tasks and to out-of-distribution tasks and environments? (Figure~\ref{fig:ood_difficulty} and Table~\ref{tab:main-results-webshop-9b})
    \item[\textbf{RQ2.}] Does \method provide an effective initialization for subsequent online RL? (Figures~\ref{fig:rl_dumbbell} and~\ref{fig:rl_speed})
    \item[\textbf{RQ3.}] Can \method learn from weaker supervision, i.e., without teacher reasoning or from failed trajectories? (Figures~\ref{fig:distillation} and~\ref{fig:webshop_data})
    \item[\textbf{RQ4.}] Does \method scale with test-time compute and model size? (Figure~\ref{fig:test_time} and Table~\ref{tab:scaling})
    \item[\textbf{RQ5.}] What makes \method effective, i.e., how does \method compare with online RL, and how does the choice of self-supervised task matter? (Figure~\ref{fig:train_efficiency} and Table~\ref{tab:ssl_variants})
\end{itemize}
Before answering each question, we outline the experimental protocol.

\textbf{Benchmarks.} We evaluate \method on three agentic benchmarks that span distinct domains and interaction styles: web navigation and online shopping with WebShop~\citep{yao2022webshop}, long-horizon planning puzzles with Sokoban~\citep{SchraderSokoban2018}, and realistic command-line tasks with Terminal-Bench Lite~\citep{OpenThoughts-TBLite} and Terminal-Bench 2.1~\citep{tbench2026tb21}. Unless otherwise noted, we report results averaged over 3 trials per task on WebShop and Sokoban, 8 on Terminal-Bench Lite, and 5 on Terminal-Bench 2.1.

\textbf{Realistic offline settings.} Beyond these domains themselves, the benchmarks differ in the source of their offline data, allowing us to test \method{} across demonstrations of varying origin and form. WebShop trajectories are human demonstrations, while Sokoban and terminal task trajectories are generated by LLMs. Sokoban trajectories come from Kimi K2.6~\citep{moonshot2026kimik26}, and the terminal task training set mixes trajectories from OpenAI o3~\citep{openai2025o3} and from the open-weight DeepSeek-V3.2~\citep{liu2025deepseek}. The Kimi K2.6 and DeepSeek-V3.2 trajectories include reasoning traces, whereas o3 is proprietary and does not expose its reasoning.

\textbf{Baselines.} We compare \method with two offline baselines trained on the same trajectories: behavior cloning (BC)~\citep{pomerleau1991efficient} and BC with an additional world modeling objective (BC + WM)~\citep{zhang2025agent}. When the offline trajectories include the teacher's reasoning traces (i.e., Sokoban and Terminal-Bench Lite), we additionally compare with reasoning distillation~\citep{hinton2015distilling,guo2025deepseek}, which fine-tunes on these traces. See Appendix~\ref{app:baselines} for details.

\textbf{Training setup.} All \method training runs use DAPO's~\citep{yu2026dapo} clip-higher, dynamic sampling, and token-level loss.
As mentioned in \S\ref{sec:method}, all \method training is \textit{single-step} with an exact-match (EM) reward over the predicted label (replaced or original) of each action and observation in the presented trajectory. Since EM reward may start off around 0 for more difficult environments, we use simple curricula for some domains. Online RL training on top of \method or baseline checkpoints also uses a DAPO variant with some domain-specific modifications, e.g., a larger horizon for Sokoban compared to WebShop. Please see Appendix~\ref{app:training} for RL hyperparameters and curricula details.

\label{sec:results}

\begin{table*}[t]
\centering
\small
\providecolor{gain}{HTML}{3E7CB1}
\renewcommand{\arraystretch}{1.2}
\setlength{\tabcolsep}{5pt}
\newcolumntype{C}{>{\centering\arraybackslash}p{1.45cm}}
\begin{tabular}{@{}l CCC CC CC}
\toprule
 & \multicolumn{3}{c}{\textbf{In-Distribution}} & \multicolumn{4}{c}{\textbf{Out-of-Distribution}} \\
\cmidrule(lr){2-4} \cmidrule(l){5-8}
 & \multicolumn{3}{c}{Same env., same task} & \multicolumn{2}{c}{Same env., \textbf{new task}} & \multicolumn{2}{c}{\textbf{New env.}, \textbf{new task}} \\
 & \multicolumn{3}{c}{\footnotesize(WebShop shopping)} & \multicolumn{2}{c}{\footnotesize(WebShop navigation)} & \multicolumn{2}{c}{\footnotesize(Terminal-Bench Lite)} \\
\cmidrule(lr){2-4} \cmidrule(lr){5-6} \cmidrule(lr){7-8}
\textbf{Model} & pass@1 & pass@3 & Reward & pass@1 & pass@3 & pass@1 & pass@3 \\
\midrule
Qwen-3.5-9B & 25.5 & 33.0 & 54.7\,{\scriptsize$\pm$0.7} & 56.6 & 63.6 & 26.4 & 41.6 \\
\hspace{0.8em}+ BC & \cellcolor{gain!40!white}45.9 & \cellcolor{gain!36!white}50.2 & \cellcolor{gain!29!white}65.7\,{\scriptsize$\pm$0.8} & \cellcolor{hi!66!white}0.0 & \cellcolor{hi!70!white}0.0 & \cellcolor{hi!44!white}1.0 & \cellcolor{hi!55!white}3.0 \\
\hspace{0.8em}+ BC + WM & \cellcolor{gain!44!white}\textbf{50.5} & \cellcolor{gain!40!white}\textbf{54.2} & \cellcolor{gain!33!white}\textbf{68.8}\,{\scriptsize$\pm$0.3} & \cellcolor{hi!40!white}35.8 & \cellcolor{hi!43!white}39.3 & \cellcolor{hi!27!white}17.0 & \cellcolor{hi!30!white}30.0 \\
\graymidrule
\hspace{0.8em}+ \textsc{Solo} (ours) & \cellcolor{gain!34!white}40.5 & \cellcolor{gain!34!white}47.8 & \cellcolor{gain!31!white}66.8\,{\scriptsize$\pm$0.6} & \cellcolor{gain!28!white}\textbf{66.8} & \cellcolor{gain!25!white}\textbf{71.7} & \cellcolor{gain!13!white}\textbf{28.7} & \cellcolor{gain!14!white}\textbf{44.0} \\
\bottomrule
\end{tabular}
\caption{\textbf{\method generalizes to new tasks and new environments.} Results of Qwen-3.5-9B trained on WebShop shopping trajectories, evaluated on the original shopping task, on a new navigation task in the same environment (goal-conditioned WebShop navigation), and on a new environment (Terminal-Bench Lite). The BC baselines fit the training task best but collapse out of distribution. The shading indicates the change from Qwen-3.5-9B, and the best result is bolded.}
\label{tab:main-results-webshop-9b}
\end{table*}

\subsection{\texorpdfstring{\method Generalizes Beyond Its Training Tasks}{SOLO Generalizes Beyond Its Training Tasks}}
\label{subsec:generalization}

In this section, we show that \method generalizes beyond the tasks on which the offline trajectories were collected. We consider two types of generalization. On Sokoban, Terminal-Bench Lite, and Terminal-Bench 2.1, the test tasks follow the same distribution as the training tasks, but we can control their difficulty, e.g., Sokoban training puzzles require pushing one or two boxes, while test puzzles require pushing up to five. In contrast, WebShop allows us to test generalization to an entirely new task in the same environment, i.e., training on online shopping and testing on web navigation, and to a new environment, i.e., training on WebShop and testing on terminal tasks in Terminal-Bench Lite.

\textbf{Generalization to harder tasks.} To evaluate \method on harder tasks, we build evaluation sets of increasing difficulty. For Sokoban, we generate new puzzles with 3, 4, and 5 boxes, beyond the one or two boxes in the training puzzles. For Terminal-Bench Lite and Terminal-Bench 2.1~\citep{merrill2026terminal,tbench2026tb21}, we group tasks into easy, medium, and hard by the difficulty annotations provided with each benchmark. As shown in Figure~\ref{fig:ood_difficulty}, \method outperforms all baselines at every difficulty level. For instance, on Sokoban, the lead of \method over the best BC baseline grows from 23.3 points on medium (3-box) puzzles to 33.0 points on hard (4-box) puzzles and 37.0 points on very hard (5-box) puzzles. In contrast, BC and BC + WM performance decreases more steeply as task difficulty increases on Sokoban. Additionally, on Terminal-Bench Lite and Terminal-Bench 2.1, the performance of these baselines falls below Qwen-3.5-9B at every difficulty level, suggesting that imitating the offline trajectories does not transfer to harder tasks.

\textbf{Generalization to new tasks.} To evaluate \method on a new task in the same environment, we construct \emph{goal-conditioned} WebShop navigation tasks, in which the agent must navigate to an environment state described in its context instead of completing a purchase. We generate these tasks automatically by taking random walks in the environment and using the visited states as goals, resulting in 420 tasks stratified by their distance from the start state (see Appendix~\ref{app:training} for details). As shown in Table~\ref{tab:main-results-webshop-9b}, \method is the only method that improves on goal-conditioned tasks, from 56.6\% to 66.8\% pass@1, while BC and BC + WM drop to 0.0\% and 35.8\%, respectively. Notably, this result holds even though the BC baselines fit the original shopping task better (e.g., 50.5\% for BC + WM vs.\ 40.5\% for \method), suggesting that \method learns how to reason correctly within the environment rather than simply imitating the policy that produced the trajectories.

\begin{wrapfigure}[14]{r}{0.45\textwidth}
\vspace{-0.15in}
\centering
\includegraphics[width=0.45\textwidth]{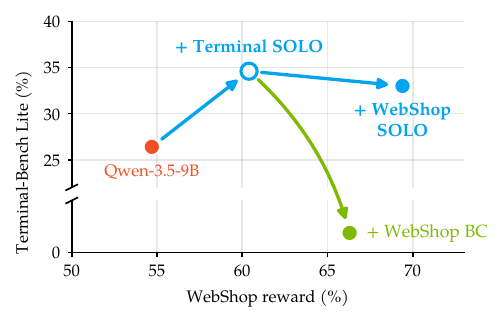}
\vspace{-10pt}
\captionsetup{skip=2pt}
\caption{\textbf{\method learns multiple new domains without forgetting.} From \method trained on terminal tasks, we continue training on WebShop with \method or BC.}
\label{fig:two_domain}
\end{wrapfigure}
\textbf{Generalization to new environments without forgetting.}  Prior work has shown that supervised fine-tuning causes more forgetting than on-policy RL, degrading performance outside the training domain~\citep{shenfeld2026rl}. We observe the same effect in our experiments. Specifically, as shown in Table~\ref{tab:main-results-webshop-9b}, when we evaluate WebShop-trained models on Terminal-Bench Lite, BC and BC + WM reduce the Terminal-Bench Lite pass@1 of Qwen-3.5-9B, while \method preserves and slightly improves it. This lack of forgetting led us to investigate whether \method also allows us to continually learn on multiple new domains consecutively. Figure~\ref{fig:two_domain} demonstrates that this is possible: starting from \method trained on terminal trajectories, we continue training on WebShop with either \method or BC. Continuing with \method improves the WebShop reward, while largely retaining the Terminal-Bench Lite pass@1 gained in the first stage. In contrast, while continuing with BC improves WebShop performance, it also erases the initial Terminal-Bench Lite gains, reducing pass@1 to 1.5\%, far below even Qwen-3.5-9B (26.4\%). Thus, \method could train one model on new domains in sequence, instead of training a model per domain and then merging them, e.g., via multi-teacher on-policy distillation~\citep{ma2026mopd,yang2026nemotron,team2026kimi}.

\subsection{\texorpdfstring{\method Provides an Effective Initialization for Online RL}{SOLO Provides an Effective Initialization for Online RL}}

We show that \method also serves as an effective initialization for subsequent online RL. While \method enables agents to learn from offline trajectories without building or running environments, a verifiable environment is sometimes also available in practice. In this case, \method can play the role of \emph{agentic pretraining}, i.e., preparing the policy on offline trajectories before online RL. To this end, we train \method, the BC baselines, and Qwen-3.5-9B with the same online RL recipe on WebShop and on 4-box Sokoban puzzles, and compare their performance before and after online RL (Figure~\ref{fig:rl_dumbbell}).

\begin{figure*}[t]
\centering
\includegraphics[width=\textwidth]{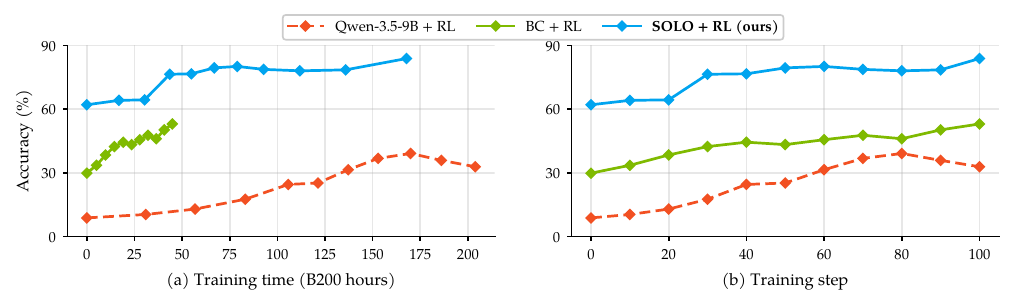}
\par\vspace{-3pt}
\captionsetup{skip=0pt}
\caption{\textbf{Online RL from \method hill climbs faster.} Accuracy (\%, pass@1) on the Sokoban development set during online RL on hard puzzles from each starting model, against (a) training time and (b) training steps.}
\label{fig:rl_speed}
\vspace{-6pt}
\end{figure*}

As shown in Figure~\ref{fig:rl_dumbbell}, \method remains an effective starting point after online RL, achieving the best performance on five of six evaluations and close to the best on the sixth (WebShop in-distribution). For instance, on Sokoban, \method with online RL outperforms Qwen-3.5-9B with online RL by up to 47.3 points, and \method outperforms Qwen-3.5-9B with online RL on every difficulty level even before any online RL. In contrast, online RL does not recover the out-of-distribution performance lost by the BC baselines: BC remains at 0.0\% on the goal-conditioned WebShop tasks, and online RL further lowers the Terminal-Bench Lite performance of both BC baselines. We conjecture that the success of \method is due to its learning to reason about the environment from offline trajectories, which online RL can then amplify rather than build from scratch.
Furthermore, online RL from \method hill climbs faster in both training time and training steps (Figure~\ref{fig:rl_speed}). For instance, \method with online RL exceeds 75\% accuracy after 30 training steps (43.5 B200 hours), while online RL from Qwen-3.5-9B and from BC stays below 55\% even after 100 training steps.

\subsection{\method{} Learns from Weaker Supervision}

We show that \method learns effectively from weaker supervision than existing offline training methods require. In practice, offline trajectories often lack the reasoning of the behavior policy, e.g., when they come from human experts or from proprietary models that hide their reasoning~\citep{openai2024o1}. Moreover, even when such reasoning is available, \method matches or outperforms reasoning distillation, which uses this additional supervision while \method does not. Furthermore, unlike behavior cloning, which typically relies on successful trajectories, \method can further improve its performance by also learning from failed trajectories.

\begin{wrapfigure}[14]{r}{0.42\textwidth}
\vspace{-0.18in}
\centering
\includegraphics[width=0.42\textwidth]{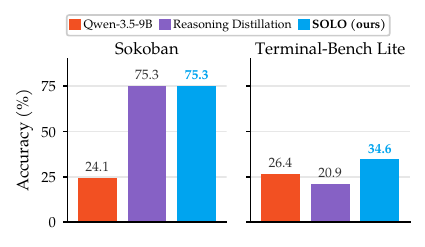}
\vspace{-16pt}
\captionsetup{skip=2pt}
\caption{\textbf{\method matches or outperforms reasoning distillation without teacher reasoning.} Accuracy (\%, pass@1); reasoning distillation uses the reasoning traces of Kimi K2.6 (Sokoban) and DeepSeek-V3.2 (Terminal-Bench Lite). Sokoban results are over all test puzzles (1--5 boxes).}
\label{fig:distillation}
\vspace{-0.2in}
\end{wrapfigure}
\textbf{Learning without teacher reasoning.} To compare with a method that uses the reasoning of the behavior policy, we consider supervised reasoning distillation~\citep{guo2025deepseek, guha2026openthoughts}, which fine-tunes the model on the full reasoning traces of a stronger teacher, i.e., Kimi K2.6 on Sokoban and DeepSeek-V3.2 on Terminal-Bench Lite. Note that this setup favors reasoning distillation, as \method uses only the actions and observations of the same trajectories. Despite this disadvantage, \method matches or outperforms reasoning distillation in pass@1 (Figure~\ref{fig:distillation}), e.g., 34.6\% vs.\ 20.9\% on Terminal-Bench Lite and 75.3\% for both methods on Sokoban. Notably, reasoning distillation even falls below Qwen-3.5-9B on Terminal-Bench Lite, consistent with prior findings that small student models can sometimes struggle to learn from the reasoning of much stronger teachers~\citep{mirzadeh2020improved,li2025small}.\par
\color{black}\hypersetup{citecolor=linkblue,linkcolor=linkblue}

\begin{figure}[t]
\centering
\providecolor{gain}{HTML}{3E7CB1}
\begin{minipage}[c]{0.5\linewidth}
\centering
\includegraphics{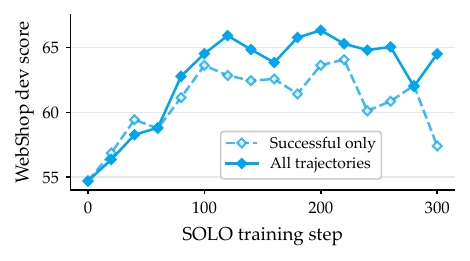}
\end{minipage}\hfill
\begin{minipage}[c]{0.46\linewidth}
\centering
\footnotesize
\renewcommand{\arraystretch}{1.05}
\setlength{\tabcolsep}{3.5pt}
\begin{tabular}{@{}lccc@{}}
\toprule
 & Successful & All & \\
 & only & trajectories & $\Delta$ \\
\midrule
\multicolumn{4}{@{}l}{\textit{WebShop shopping (ID)}} \\
\quad Accuracy & 36.3 & 40.5 & \cellcolor{gain!67!white}$+$4.2 \\
\quad Reward & 62.3 & 66.8 & \cellcolor{gain!70!white}$+$4.5 \\
\midrule
\multicolumn{4}{@{}l}{\textit{WebShop navigation (OOD)}} \\
\quad Accuracy & 64.2 & 66.8 & \cellcolor{gain!53!white}$+$2.6 \\
\bottomrule
\end{tabular}
\end{minipage}
\vspace{-0.6em}
\caption{\textbf{Failed trajectories improve \method.} Training \method on all WebShop trajectories, including failed ones, rather than on successful ones only. Left: WebShop development score of each checkpoint (step 0 is Qwen-3.5-9B). Right: test accuracy (pass@1) and reward of the selected checkpoints on WebShop shopping (ID) and WebShop navigation (OOD).}
\label{fig:webshop_data}
\end{figure}

\textbf{Learning from failed trajectories.} Since \method conditions each self-supervised task on the outcome of the trajectory, it can also learn from failed trajectories, which behavior cloning typically discards. To examine this, we train \method on WebShop with either only the successful human trajectories or all collected trajectories, including failed ones. As shown in Figure~\ref{fig:webshop_data}, training on all trajectories improves both the development score during training and the final performance, e.g., pass@1 from 36.3\% to 40.5\% on the original shopping task and from 64.2\% to 66.8\% on the goal-conditioned navigation tasks. In contrast, behavior cloning does not benefit from failed trajectories: BC trained on all trajectories performs far worse, and even reward-conditioned BC underperforms the success-filtered BC (Appendix~\ref{app:bc_reward}). One likely explanation for why \method, unlike BC, benefits from failed trajectories is that reasoning about why actions led to failure helps it distinguish effective actions from sub-optimal ones.

\subsection{\texorpdfstring{\method Scales with Test-Time Compute and Model Size}{SOLO Scales with Test-Time Compute and Model Size}}

We show that \method scales with both test-time compute and model size. Since \method trains the policy to reason about environment dynamics, this reasoning can be further exploited at test time by sampling more trajectories or by reasoning longer at each step. Furthermore, as \method trains the current policy on its own responses, it can be applied to larger models without changing the recipe. We examine these two aspects in turn: test-time scaling and scaling to larger models.

\begin{figure*}[t]
\centering
\includegraphics[width=\textwidth]{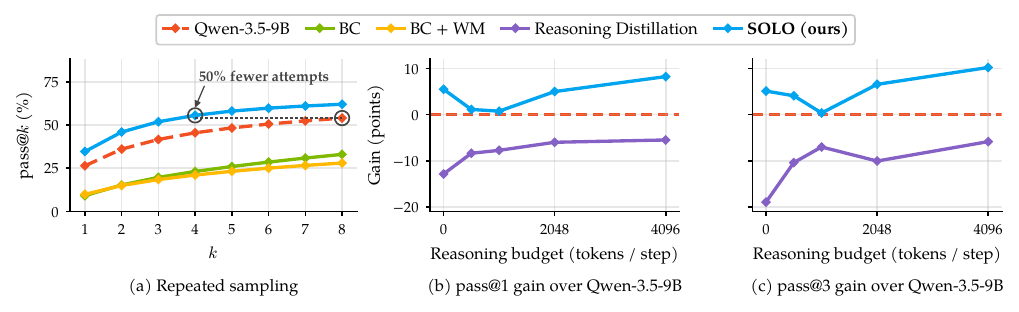}
\par\vspace{-3pt}
\captionsetup{skip=0pt}
\caption{\textbf{\method scales with test-time compute.} Results on Terminal-Bench Lite. (a) pass@$k$ of each method; \method matches the pass@8 of Qwen-3.5-9B with half as many attempts. (b, c) Gain over Qwen-3.5-9B in pass@1 and pass@3 as the per-step reasoning budget grows (0 disables reasoning).}
\label{fig:test_time}
\vspace{-6pt}
\end{figure*}

\textbf{Test-time scaling.} \method benefits more from test-time compute~\citep{snell2025scaling} than the baselines, both when sampling more trajectories and when reasoning longer at each step. First, we sample eight trajectories per task and report pass@$k$~\citep{chen2021evaluating} on Terminal-Bench Lite (Figure~\ref{fig:test_time}(a)). \method outperforms every baseline at every $k$ and keeps its lead over Qwen-3.5-9B as $k$ grows (+8.2 points at $k=1$ and +8.0 points at $k=8$), indicating that \method solves tasks that Qwen-3.5-9B genuinely cannot solve, rather than only making its existing solutions more likely~\citep{yue2025does}. As a result, \method matches the pass@8 of Qwen-3.5-9B with only four attempts, while the BC baselines solve fewer tasks even with eight attempts (33.0\% and 28.0\%) than \method does with one (34.6\%). Next, we vary the per-step reasoning budget~\citep{muennighoff2025s1} (Figure~\ref{fig:test_time}(b, c)). The gain of \method over Qwen-3.5-9B grows beyond 1,024 tokens, reaching +8.2 and +10.2 points in pass@1 and pass@3 at 4,096 tokens, while reasoning distillation stays below the untrained baseline at every budget.

\begin{wraptable}[12]{r}{0.46\textwidth}
\vspace{-0.02in}
\centering
\providecolor{gain}{HTML}{3E7CB1}
\renewcommand{\arraystretch}{1.2}
\setlength{\tabcolsep}{7.5pt}
\small
\begin{tabular}{l ccc}
\toprule
 & \multicolumn{3}{c}{\textbf{Terminal-Bench 2.1}} \\
\cmidrule(l){2-4}
\textbf{Model} & pass@1 & pass@3 & pass@5 \\
\midrule
Qwen-3.5-27B & 41.8 & 54.4 & 59.6 \\
\hspace{0.8em}+ \textsc{Solo} (ours) & \cellcolor{gain!65!white}\textbf{46.7} & \cellcolor{gain!68!white}\textbf{59.7} & \cellcolor{gain!54!white}\textbf{62.9} \\
\midrule
gpt-oss-20B & 13.0 & 19.9 & 22.5 \\
\hspace{0.8em}+ \textsc{Solo} (ours) & \cellcolor{gain!47!white}\textbf{15.5} & \cellcolor{gain!63!white}\textbf{24.4} & \cellcolor{gain!70!white}\textbf{28.1} \\
\bottomrule
\end{tabular}
\caption{\textbf{Scaling \method to larger models and different architectures.} Accuracy (\%, pass@$k$) on Terminal-Bench 2.1 of Qwen-3.5-27B and gpt-oss-20B trained with \method on the terminal trajectories.}
\label{tab:scaling}
\vspace{-0.1in}
\end{wraptable}

\textbf{Scaling to larger models and different model families.} We examine whether the gains of \method hold for models that may be larger or have a different architecture by training Qwen-3.5-27B and gpt-oss-20B~\citep{openai2025gptoss}, a mixture-of-experts model, on the terminal trajectories and evaluating them on Terminal-Bench 2.1 (Table~\ref{tab:scaling}). We find that \method improves both models at every $k$, improving pass@1 from 41.8\% to 46.7\% for Qwen-3.5-27B and from 13.0\% to 15.5\% for gpt-oss-20B, with similar or larger gains in pass@3 and pass@5 (e.g., +5.6 points in pass@5 for gpt-oss-20B). The gain on Qwen-3.5-27B (+4.9 points in pass@1) is comparable to that on Qwen-3.5-9B (22.7\% to 27.4\%, +4.7 points), suggesting that the benefit of \method is not diminished as the initialization for \method becomes stronger. \method also improves gpt-oss-20B, which comes from a different model family and starts from a much lower success rate, indicating that \method relies neither on properties specific to Qwen-3.5 models nor on a strong initial policy.

\subsection{\texorpdfstring{Analysis and Ablations}{Analysis and Ablations}}

In this section, we provide further analysis and ablations of \method: a direct comparison with online RL, the choice of self-supervised task, and evidence that \method better understands the environment. More experiments (e.g., whether the self-supervised reward tracks downstream performance and BC with reward conditioning) are in Appendix~\ref{app:extra}.

\begin{wrapfigure}[15]{r}{0.42\textwidth}
\vspace{-0.18in}
\centering
\includegraphics[width=0.42\textwidth]{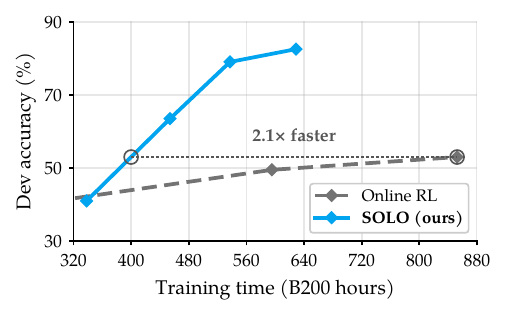}
\vspace{-16pt}
\captionsetup{skip=2pt}
\caption{\textbf{\method is more efficient than online RL.} Accuracy (\%) on the in-distribution Sokoban dev set for online RL and \method, both from Qwen-3.5-9B and optimized with DAPO. Online RL interacts with the environment, while \method uses only offline trajectories.}
\label{fig:train_efficiency}
\vspace{-0.2in}
\end{wrapfigure}
\textbf{Direct comparison with online RL.} We directly compare \method trained only on offline trajectories with online RL from Qwen-3.5-9B on Sokoban. Both are optimized with the same DAPO objective, and differ only in their tasks: online RL interacts with the environment online and is rewarded by task success, while \method solves self-supervised tasks built from offline trajectories. Note that Sokoban is a text-based environment, so online interaction is very cheap. Nevertheless, \method reaches higher accuracy than online RL on Sokoban, and the gap is more significant when measured against training time (Figure~\ref{fig:train_efficiency}), e.g., \method reaches the final accuracy of online RL (53.0\% after 853 B200 hours) 2.1$\times$ faster. We attribute this to two reasons. First, online RL is difficult to hill climb when the reward is sparse~\citep{andrychowicz2017hindsight}, i.e., when the initial policy rarely succeeds, while \method builds easier, verifiable tasks that the policy can climb more quickly. Second, online RL requires multi-step rollouts (up to 32 steps for Sokoban), while \method turns each trajectory into a single-step task, which makes each training step much cheaper.\par
\color{black}\hypersetup{citecolor=linkblue,linkcolor=linkblue}

\begin{wraptable}[7]{r}{0.42\textwidth}
\vspace{-0.15in}
\centering
\small
\begin{tabular}{lc}
\toprule
Self-supervised task & Accuracy (\%) \\
\midrule
Jigsaw & 47.5 \\
Next observation prediction & 57.0 \\
\textbf{Replacement detection (\method)} & \textbf{89.3} \\
\bottomrule
\end{tabular}
\caption{\textbf{Choice of self-supervised RL task.} Accuracy (\%) on 1--2 box Sokoban puzzles.}
\label{tab:ssl_variants}
\vspace{-0.1in}
\end{wraptable}
\textbf{Choice of self-supervised RL task.} Beyond replacement detection, offline trajectories support other self-supervised tasks. We compare \method's replacement detection with two alternatives built from the same Sokoban trajectories: \emph{jigsaw}~\citep{noroozi2016unsupervised}, which asks the policy to recover the original order of shuffled steps, and \emph{next observation prediction}, which extends next token prediction~\citep{radford2019language,brown2020language} to agent trajectories by asking the policy to predict the observation that follows a sequence of actions. As shown in Table~\ref{tab:ssl_variants}, replacement detection outperforms both alternatives on the in-distribution Sokoban evaluation. Moreover, next observation prediction relies on exact match being a feasible reward, which holds for Sokoban boards but not for domains such as terminal tasks, where long outputs are rarely predicted exactly and partial correctness would need to be judged by an LLM. In contrast, replacement detection only requires predicting a label for each step, which can be verified exactly in any domain. Details are in Appendix~\ref{app:ssl_variants}.\par
\begin{wrapfigure}[12]{r}{0.5\textwidth}
\vspace{-0.17in}
\centering
\includegraphics[width=0.5\textwidth]{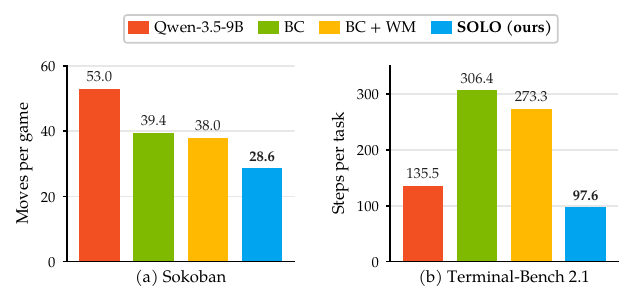}
\vspace{-16pt}
\captionsetup{skip=2pt}
\caption{\textbf{\method solves tasks in fewer steps.} Mean number of moves per Sokoban game and steps per Terminal-Bench 2.1 task of Qwen-3.5-9B trained with each method.}
\label{fig:turns}
\vspace{-0.15in}
\end{wrapfigure}
\textbf{Evidence of better environment understanding.} If \method helps the policy learn how its actions affect the environment, the policy should reach its goal with fewer unnecessary actions at evaluation time. We measure this efficiency as the mean episode length of Qwen-3.5-9B trained with each method (Figure~\ref{fig:turns}). On Sokoban, \method uses 46\% fewer moves per game than the base Qwen-3.5-9B and 25--27\% fewer than the BC baselines. On Terminal-Bench 2.1, \method uses 28\% fewer steps per task than the base model, whereas BC and BC + WM more than double the number of steps (by 126\% and 102\%, respectively). Finally, we also find that \method's self-supervised reward correlates positively with downstream task performance over the course of training (Figure~\ref{fig:ssl_vs_task} in Appendix~\ref{app:ssl_vs_task}), further suggesting that learning to solve self-supervised tasks derived from offline interaction improves how the policy acts in the environment.

\section{Related Work}
\label{sec:related}

\textbf{Learning from offline trajectories.} 
Unlike classical behavior cloning (BC)~\citep{pomerleau1991efficient},  which imitates recorded actions of the behavior policy in an offline trajectory, reasoning distillation imitates the reasoning as well as the actions of a stronger LLM teacher~\citep{zeng2024agenttuning,guo2025deepseek,song2026agent,guha2026openthoughts}. To reduce the mismatch between the reasoning of the stronger teacher and the student model being trained, recent work has proposed rewriting the teacher traces with the student~\citep{karan2026finetuning, mendes2026making}. Alternatively, offline RL methods estimate the value of recorded actions for the original task~\citep{levine2020offline,kumar2020conservative}. Like \method, Early Experience~\citep{zhang2025agent} also trains agents to reason about environment dynamics, predicting the states that follow their own alternative actions (i.e., implicit world modeling), but still requires executing these actions in the environment, trains with a supervised loss instead of RL, and requires a subsequent BC phase. Therefore, unlike \method, which constructs self-supervised tasks to learn to reason about the environment with on-policy RL, these prior approaches learn from offline traces by imitating actions, reasoning, or dynamics.

\textbf{Learning from online interaction.} Online RL trains agents on the consequences of the actions they take in an environment, which has motivated building verifiable environments~\citep{pan2025training,yang2026swe,wang2026cua} and multi-step RL algorithms for LLM agents~\citep{zhou2024archer,wang2025ragen}. To improve sample efficiency, hybrid Q-learning combines offline trajectories with new online interaction~\citep{song2023hybrid}, and recent agentic methods extract more supervision from each online rollout, e.g., ECHO trains the policy to predict the terminal outputs that follow its commands~\citep{shrivastava2026echo}, and ROFT fine-tunes the agent on its own explanations of its online attempts without RL~\citep{light2026shockingly}. While these methods use different training signals, they all rely on running the environment to collect new experience during training. In contrast, \method samples a single text rollout for each self-supervised task without executing any action in the environment, and, when an environment is available, can improve further with subsequent online RL (\S\ref{sec:results}).

\textbf{Self-supervised tasks for reasoning.} Self-supervised learning constructs tasks from the data itself, e.g., predicting masked tokens~\citep{devlin2019bert} or detecting tokens replaced with plausible alternatives~\citep{clark2020electra}. Recent work extends this idea to RL for reasoning on unlabeled text: Quiet-STaR and RLP reward reasoning that improves the prediction of subsequent text~\citep{zelikman2024quiet,hatamizadeh2026rlp}, and Golden Goose turns passages into verifiable RL tasks by asking the model to recover a masked reasoning step among plausible alternatives, relying on a frontier model (GPT-5) to select the step and generate the distractors~\citep{lu2026golden}. Unlike \method, these objectives are built on long-form reference text rather than offline agent trajectories. Additionally, these methods assume their reference is correct, while \method can also learn from failed trajectories since the agent interaction still reflects the true environment dynamics.

\section{Conclusion}
\label{sec:conclusion}

We proposed \method, a framework for on-policy RL from offline agent trajectories that does not require building or running environments. \method bypasses the environment bottleneck by turning each recorded trajectory into a self-supervised task. Specifically, it replaces selected actions or observations with plausible alternatives and rewards the policy for identifying the replacements in a single response. As the labels come from the task construction, \method learns from trajectories of any origin, including human demonstrations, algorithmic solvers, and proprietary models that hide their reasoning, and from both successful and failed trajectories. Across WebShop, Sokoban, Terminal-Bench Lite, and Terminal-Bench 2.1, \method outperforms behavior cloning and world modeling baselines, with the largest gains on harder tasks and under task and environment shifts. \method also preserves performance on held-out environments and provides a strong initialization for subsequent online RL. 

\section*{Acknowledgements}

We thank the members of the AI Interaction and Learning (AIIL) team at Microsoft Research for their helpful discussions and feedback. We also thank Dongmei Zhang for her helpful feedback on this project. EM and AR are supported by the Microsoft Research Fellowship.

\bibliographystyle{plainnat}
\bibliography{references}

\clearpage
\appendix
\section{\texorpdfstring{Experimental Setup Details}{Experimental Setup Details}}
\label{app:setup}

\subsection{\texorpdfstring{Baselines}{Baselines}}
\label{app:baselines}

As mentioned at the beginning of \S\ref{sec:results}, we compare \method with two offline baselines that train $\pi_\theta$ on $\mathcal{D}_{\mathtt{off}}$ with supervised fine-tuning. We use the notation of \S\ref{subsec:problem_setup}: each trajectory $\tau=(p,a_0,\ldots,a_{T-1},o_T,r)\in\mathcal{D}_{\mathtt{off}}$ has interaction history $h_t=(p,a_0,\ldots,o_t)$ at step $t$. Following common practice, both baselines train only on successful trajectories, i.e., those with $r=1$ (filtered behavior cloning). As we find in Appendix~\ref{app:bc_reward}, this is the most favorable choice for the BC baseline.

\textbf{Behavior cloning (BC).} BC treats each recorded action $a_t$ as a token sequence and minimizes its negative log-likelihood given the preceding history:
\begin{equation}
\mathcal{L}_{\mathtt{BC}}(\theta) = -\,\mathbb{E}_{\tau\sim\mathcal{D}_{\mathtt{off}}}\left[\mathbb{1}[r=1]\sum_{t=0}^{T-1}\log\pi_\theta(a_t\mid h_t)\right].
\label{eq:bc}
\end{equation}

\textbf{BC + World Modeling (BC + WM).} BC + WM extends Eq.~\eqref{eq:bc} by also training $\pi_\theta$ to predict the observation that the environment returns after each action. This amounts to applying the negative log-likelihood loss to all action and observation tokens of each successful trajectory:
\begin{equation}
\mathcal{L}_{\mathtt{BC+WM}}(\theta) = -\,\mathbb{E}_{\tau\sim\mathcal{D}_{\mathtt{off}}}\left[\mathbb{1}[r=1]\sum_{t=0}^{T-1}\Big(\log\pi_\theta(a_t\mid h_t)+\log\pi_\theta(o_{t+1}\mid h_t,a_t)\Big)\right].
\end{equation}%
The second term trains $\pi_\theta$ as an implicit world model of the environment, similar to \citet{zhang2025agent}'s implicit world modeling objective.

\textbf{Reasoning distillation.} When the offline trajectories include the reasoning traces of the behavior policy, reasoning distillation extends Eq.~\eqref{eq:bc} by training $\pi_\theta$ on each reasoning trace together with the action it justifies. We use this baseline on Sokoban, whose trajectories include the reasoning of Kimi K2.6, and on Terminal-Bench Lite, whose DeepSeek-V3.2 trajectories include the per-step analysis and plan of the agent (o3 trajectories have no reasoning and contribute only actions).

\subsection{\texorpdfstring{Training and Evaluation Details}{Training and Evaluation Details}}
\label{app:training}

\textbf{Common setup.} All methods start from an off-the-shelf model, which for most of our experiments is Qwen-3.5-9B~\citep{qwen2026qwen35}, and are trained on a single node with 8 NVIDIA B200 GPUs using the slime framework~\citep{slime_github} (Megatron-LM~\citep{shoeybi2019megatron} for training and SGLang~\citep{zheng2024sglang} for rollouts). \method uses DAPO~\citep{yu2026dapo}: group-normalized advantages with a token-level loss, asymmetric clipping ($\epsilon_{\text{low}}=0.2$, $\epsilon_{\text{high}}=0.28$), dynamic sampling that discards groups whose rewards are all equal, and truncated importance sampling~\citep{espeholt2018impala} with clip $= 2.0$. 
When a response does not close its reasoning or does not produce a valid label sequence within the length limit, we apply budget forcing~\citep{muennighoff2025s1}: we append a short instruction that asks for the final answer, let the model generate a few more tokens, and exclude the forced tokens from the loss. The inclusion of budget forcing in our pipeline is a deviation from the canonical DAPO implementation. However, this choice allows us to train with smaller token budgets and get reward on a large percentage of reasoning traces. 
We use Adam~\citep{kingma2014adam} with a constant learning rate of $10^{-6}$, weight decay 0.1, and 8 rollouts per task sampled with temperature 1.0. Each position is selected for replacement with probability $\alpha=0.3$, and at least one position is always replaced.

\paragraph{Environment-specific settings.}\label{app:env_settings}
Table~\ref{tab:solo_hparams} summarizes the environment-specific training settings. For the replacement selection process from \S\ref{subsec:ssl-task}, when actions and observations are tightly coupled, as in Sokoban, we instead sample action--observation pairs $(a_t,o_{t+1})$ together. When the offline data contain multiple behavior policy rollouts per task, as with terminal tasks, we either sample from the trajectory or replace the selected step with the step from another trajectory of the same task that has the highest TF-IDF~\citep{salton1988term} cosine similarity to it. For Qwen-3.5-27B terminal training, we find that the 9B training task is too easy, as before any training, the base model already detects corruptions drawn from the same trajectory almost perfectly (balanced accuracy 0.94, versus 0.67 for the 9B base model), so these examples quickly saturate and contribute little learning signal. We therefore draw every replacement from another trajectory of the same task, without falling back to the trajectory itself, and replace actions and observations. We set $\alpha=0.1$ within a window covering 75\% of the trajectory. We also add back DAPO's overlong penalty over the last 4{,}096 of the 16{,}384 response tokens, since 27B responses otherwise grew until most reached the cap. gpt-oss-20B uses the 9B settings unchanged, with prompts and responses rendered in its harmony chat format.

\begin{table}[h]
\centering
\footnotesize
\renewcommand{\arraystretch}{1.15}
\setlength{\tabcolsep}{3pt}
\begin{tabular}{@{}lccc@{}}
\toprule
 & \textbf{WebShop} & \textbf{Sokoban} & \textbf{Terminal tasks} \\
\midrule
Offline trajectories & Human (986 train) & Kimi K2.6 (2,000) & o3 + DeepSeek-V3.2 (9,235) \\
Tasks per step $\times$ rollouts & $32\times8$ & $8\times8$ & $16\times8$ \\
Max response length & 8,192 & 16,384 + 4,096 (forced) & 16,384 \\
KL coefficient & 0 & 0.001 & 0 \\
Training steps (selected) & 300 (200) & 600 (500) & 300 (300) \\
Replaced positions & actions, observations & actions, observations & observations \\
Reward & $0.9\,$EM $+\,0.1\,$format & EM $-$ overlong penalty & $0.9\,$EM $+\,0.1\,$format \\
Outcome conditioning & reward breakdown & solved / unsolved & episode reward \\
\bottomrule
\end{tabular}
\caption{\textbf{Environment-specific settings of \method training.} EM denotes the exact-match reward over the predicted label sequence. Training steps report the total number of steps and, in parentheses, the step of the selected checkpoint.}
\label{tab:solo_hparams}
\end{table}

\textbf{Baseline training.} BC, BC + WM, and reasoning distillation use Adam with a learning rate of $10^{-5}$, cosine decay to $10^{-6}$ with 10\% warmup, weight decay 0.1, and $(\beta_1,\beta_2)=(0.9,0.95)$. All baseline methods are trained under an identical number of optimizer steps and checkpoint selection as \method.

\paragraph{Datasets and development for offline learning.}
All methods within a domain learn from the same pool of recorded agent trajectories: \method uses successful and failed trajectories, while BC and BC+WM imitate only the successful ones.
On \textbf{WebShop}~\citep{yao2022webshop}, we use the human demonstrations released with the benchmark after deduplication with the test and development sets: 986 training trajectories, 504 of which end in a successful purchase.
On \textbf{Sokoban}, we use 2{,}000 trajectories of Kimi K2.6~\citep{moonshot2026kimik26} on procedurally generated puzzles, of which 1{,}985 solve the puzzle; test puzzles have maps disjoint from the training puzzles.
On \textbf{Terminal-Bench}, we combine two public trajectory datasets: Endless Terminals~\citep{gandhi2026endless}, o3~\citep{openai2025o3} attempts on automatically generated Linux tasks with verified outcomes, and Terminal-Lego~\citep{yang2026terminallego}, DeepSeek-V3.2~\citep{liu2025deepseek} attempts with success rewards.
After quality filtering and removing tasks that overlap with the downstream evals, SOLO trains on 9{,}235 trajectories (7{,}232 DeepSeek-V3.2, 2{,}003 o3; 7{,}553 successful) and BC on the 5{,}904 successful ones (4{,}701 DeepSeek-V3.2, 1{,}203 o3).
For terminal tasks, SOLO's corrupted observations can also be taken from sibling trajectories: other attempts at the same task, recorded from a different point in the environment.
These siblings come from all attempts at the same task, including trajectories by models whose data we never train on: Terminal-Lego's attempts by GLM-5~\citep{zeng2026glm}, Claude Opus 4.6~\citep{anthropic2026opus46} and Qwen3.5-Plus~\citep{qwen2026qwen35} on the same tasks, alongside other DeepSeek-V3.2 and o3 attempts.
On WebShop and Sokoban, we select the checkpoint with the best score on a held-out development set: 400 development goals for WebShop taken from the 1{,}000-goal development set and 1{,}000 development puzzles for Sokoban.
For terminal tasks, we report the final checkpoint performance for every method and model.

\paragraph{Online RL.} For the online RL experiments (\S\ref{sec:experiments}), we start from each checkpoint and train with the same recipe with a binary task-success reward. On WebShop, we train for 120 training steps with 32 goals $\times$ 8 episodes per training step on 10,587 training goals, with at most 15 steps per episode with the same DAPO with budget-forcing recipe we used for \method. On Sokoban, we train for 100 training steps with 16 puzzles $\times$ 16 episodes per training step on 10,000 newly generated 4-box puzzles (the hard difficulty mentioned in \S\ref{sec:results}), with at most 32 moves and 4,096 reasoning tokens per move. Due to computational constraints, we disabled dynamic sampling for all Sokoban RL runs used in Figure~\ref{fig:rl_speed}. However, dynamic sampling was used in Figure~\ref{fig:train_efficiency} for a completely matched setup with \method{}.
Finally, we select the checkpoint with the best development success rate. For Sokoban, we create a new 400-example development set with 4-box tasks that are in-distribution to the online RL training dataset.

\paragraph{Evaluation.} Earlier steps' reasoning is kept in the history for all evaluations (except for gpt-oss-20B, whose harmony chat template automatically strips earlier reasoning), and reasoning longer than the per-step budget is force-closed.
\begin{itemize}[topsep=0.0pt,itemsep=0.2pt,leftmargin=5.5mm]
    \item \textit{WebShop.} We evaluate on 500 test goals with 3 seeds, temperature 0.4, top-$p$ 0.95, at most 15 steps, and 2,048 reasoning plus 128 action tokens per step. A task is successful if its reward is exactly 1. The goal-conditioned tasks are built from 500 random walks from the test goals; we use the 420 targets at depths 2--6 (84 per depth), and a task is successful if the agent reaches the target product page with matching options.
    \item \textit{Sokoban.} We evaluate on 200 in-distribution puzzles (1--2 boxes) and 100 puzzles each with 3, 4, and 5 boxes, with 3 seeds, temperature 0.4, at most 64 moves, and 4,096 reasoning tokens per move. All puzzles are generated with grid sizes 7--9 and wall densities 0, 0.05, and 0.10, and are disjoint from the training puzzles.
    \item \textit{Terminal-Bench Lite.} We evaluate on the 100 tasks of OpenThoughts-TBLite with a custom harness following the rollout format of Endless Terminals~\citep{gandhi2026endless}, 8 seeds, temperature 0.6, at most 16 steps, and 4,096 reasoning tokens plus a maximum of 8,192 action tokens per step. Difficulty groups follow the annotations of each task, i.e., easy, medium, and hard (which also includes tasks designated `expert' and `very hard'). A trial is successful if the verifier reward is 1.
    \item \textit{Terminal-Bench 2.1.} We evaluate on the 89 tasks of Terminal-Bench 2.1~\citep{tbench2026tb21} with the official Terminus 2 harness~\citep{merrill2026terminal} and 5 seeds, following the official evaluation setting. Because we run tasks in gVisor\footnote{\url{https://gvisor.dev/}} sandboxes with limited CPU compute, we increase each task's maximum run time by $3\times$. Difficulty groups follow the human annotations of each task, i.e., easy, medium, and hard. A trial is successful if the verifier reward is 1.
\end{itemize}
We report pass@1 as the per-task success rate averaged over seeds and tasks, and pass@$k$ with the unbiased estimator of \citet{chen2021evaluating}. In tables, bold indicates the best result.

\subsection{\texorpdfstring{Alternative Self-Supervised Tasks}{Alternative Self-Supervised Tasks}}
\label{app:ssl_variants}

We describe the two alternative self-supervised tasks in Table~\ref{tab:ssl_variants} using the notation of \S\ref{sec:method}. Both tasks are built from the same offline trajectories $\tau=(p,a_0,\ldots,a_{T-1},o_T,r)\in\mathcal{D}_{\mathtt{off}}$ as \method, use a single-step prompt $q$ with a target $y$ determined by $\tau$, and are trained with the same exact-match reward $r_{\mathtt{SSL}}(\hat{y},y)=\mathbb{1}[\hat{y}=y]$ and DAPO.

\paragraph{Jigsaw.} Following \citet{noroozi2016unsupervised}, we shuffle the steps of a trajectory and ask the policy to recover their original order. We keep the prompt $p$ and the terminal observation $o_T$ fixed, and sample two independent random permutations: $\sigma$ over the intermediate observations $\{1,\ldots,T-1\}$ and $\rho$ over the actions $\{0,\ldots,T-1\}$. The shuffled sequence is $\hat{\tau}=(p,a_{\rho(0)},o_{\sigma(1)},\ldots,o_{\sigma(T-1)},a_{\rho(T-1)},o_T)$, and the target $\mathbf{y}=(\sigma^{-1},(a_0,\ldots,a_{T-1}))$ consists of the original order of the intermediate observations and the original action sequence. The policy receives a reward of $1$ only if both are exactly correct.

\paragraph{Next observation prediction.} Analogous to next token prediction~\citep{radford2019language,brown2020language}, we ask the policy to predict the observation that results from a sequence of actions. We sample a contiguous segment of length $n$ starting at step $t$, and give the policy the starting observation $o_t$ and the actions $(a_t,\ldots,a_{t+n-1})$, with the intermediate observations $o_{t+1},\ldots,o_{t+n-1}$ hidden. The target is the resulting observation, i.e., $y=o_{t+n}$.

\subsection{Alternative Reward Designs}

Early in the project, we tried alternatives to the exact-match reward used in all \method experiments, but found that these rewards tended to generalize poorly. Specifically, we experimented with trajectory-level F1-score and accuracy rewards, which could give a trajectory a positive reward (partial credit) even if not all replacement actions and observations were detected correctly. We believe that optimizing with these reward choices did not transfer to downstream task success since suboptimal reasoning was often rewarded without explicit credit assignment. During the exact match reward training runs in the paper, we did compute and log F1-score and accuracy rewards, and found them to plateau in far fewer steps than exact-match reward, which may also explain this result.

\section{Additional Results}
\label{app:extra}

\begin{figure}[t]
\centering
\includegraphics[width=\linewidth]{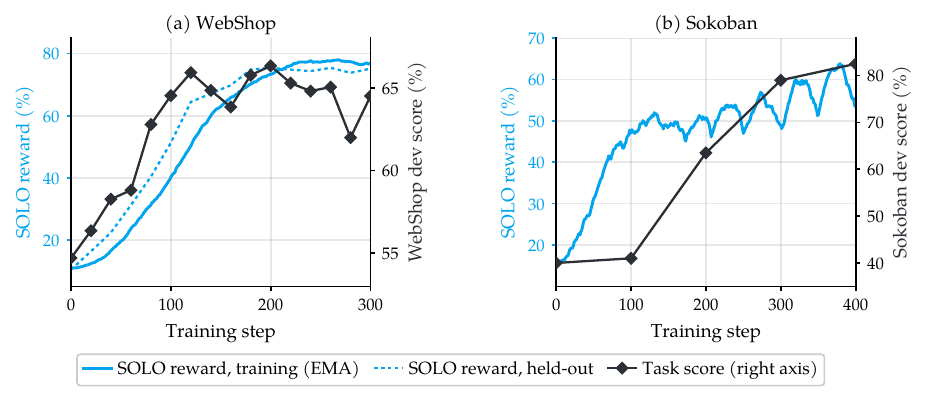}
\caption{\textbf{The self-supervised reward tracks downstream performance.} \method reward (left axis) and downstream performance (right axis) over training. (a) shows \method's results on WebShop reward on training batches and on held-out trajectories, and the WebShop dev score. (b) presents \method's reward on Sokoban training batches and the in-distribution solve rate. Training rewards are smoothed with an exponential moving average. The step 0 point is the untrained Qwen-3.5-9B.}
\label{fig:ssl_vs_task}
\end{figure}

\subsection{\texorpdfstring{Self-Supervised Reward and Downstream Performance}{Self-Supervised Reward and Downstream Performance}}
\label{app:ssl_vs_task}

We examine whether the self-supervised reward of \method{} tracks downstream performance by comparing them across training checkpoints on WebShop and Sokoban (Figure~\ref{fig:ssl_vs_task}). On WebShop, the held-out reward and downstream performance are strongly correlated, with a Pearson correlation $r=0.92$. However, after around 180 training steps, the self-supervised reward plateaus, and the downstream performance fluctuates around 65\%.
Interestingly, in some domains, the downstream gains appear only after a delay of several training steps. For instance, on Sokoban, the solve rate barely changes early in training while the \method reward rises quickly, and improves substantially only later. Thus, progress on the self-supervised task can take time to transfer to the downstream task, and early checkpoints may understate the final improvement.
While these results do not establish a causal link between optimizing \method's reward (improving at the self-supervised learning task) and downstream performance, they, along with the rest of the downstream evaluations in the paper, suggest that progress on the self-supervised task translates into downstream gains. Finally, the figure also suggests that the self-supervised reward can serve as a useful signal to monitor training.

\subsection{Behavior Cloning Ablations}
\label{app:bc_reward}

\begin{wraptable}[17]{r}{0.55\textwidth}
\vspace{-0.15in}
\centering
\providecolor{gain}{HTML}{3E7CB1}
\renewcommand{\arraystretch}{1.2}
\setlength{\tabcolsep}{3pt}
\small
\begin{tabular}{@{}ll cc c@{}}
\toprule
 & & \multicolumn{2}{c}{\textbf{In-Dist.}} & \textbf{Out-of-Dist.} \\
 & & \multicolumn{2}{c}{\footnotesize(shopping)} & \footnotesize(navigation) \\
\cmidrule(lr){3-4} \cmidrule(l){5-5}
\textbf{Data} & \textbf{Model} & pass@1 & Reward & pass@1 \\
\midrule
-- & Qwen-3.5-9B & 25.5 & 54.7 & 56.6 \\
\midrule
\multirow{2}{*}{Success} & BC & 45.9 & 65.7 & 0.0 \\
 & BC + WM & 50.5 & 68.8 & 35.8 \\
\midrule
\multirow{3}{*}{All} & BC & \cellcolor{hi!70!white}29.7 & \cellcolor{hi!55!white}55.6 & 0.5 \\
 & BC + WM & \cellcolor{hi!40!white}45.1 & \cellcolor{hi!21!white}67.4 & \cellcolor{hi!50!white}27.4 \\
 & BC, reward-cond. & \cellcolor{hi!30!white}43.0 & \cellcolor{hi!24!white}63.8 & 0.0 \\
\bottomrule
\end{tabular}
\caption{\textbf{Unlike \method, BC cannot learn from failed trajectories.} Results of Qwen-3.5-9B trained on successful WebShop trajectories only or on all trajectories, including failed ones. Red shading indicates the drop from the same variant trained on successful trajectories only (BC for reward-conditioned BC).}
\label{tab:bc_reward}
\vspace{-0.05in}
\end{wraptable}

In Figure~\ref{fig:webshop_data}, we demonstrated how, on WebShop, \method benefits from adding additional failed trajectories to the training dataset. In this section, we investigate whether adding failures also benefits BC. 

Table~\ref{tab:bc_reward} compares each BC variant trained on successful trajectories only with the same variant trained on all trajectories, including failed ones. Unlike \method, no BC variant benefits from failed trajectories. Adding them lowers BC from 45.9\% to 29.7\% pass@1 in distribution, barely above Qwen-3.5-9B (25.5\%), and lowers BC + WM from 50.5\% to 45.1\% in distribution and from 35.8\% to 27.4\% on navigation. Since \method conditions the policy on the outcome of each trajectory, we also train BC on all trajectories with the same reward conditioning. Reward conditioning recovers most of the drop (43.0\%) but still does not improve over BC trained on successful trajectories only, and BC and reward-conditioned BC still fail on navigation ($\leq$0.5\%). In contrast, \method improves with failed trajectories both in distribution (36.3\% to 40.5\%) and out of distribution (64.2\% to 66.8\%; Figure~\ref{fig:webshop_data}). This suggests that the gains of \method come from reasoning about the trajectories, including why failed actions fail, rather than from imitating them or conditioning on their outcomes.

\end{document}